\documentclass[10pt,twocolumn,letterpaper]{article}

\usepackage[pagenumbers]{cvpr}      % To produce the REVIEW version
\usepackage[table]{xcolor}
\usepackage{booktabs}
\usepackage{graphicx}
\usepackage[T1]{fontenc}
\usepackage{booktabs}
\usepackage{multirow}
\usepackage{adjustbox}
\usepackage[table]{xcolor}

\definecolor{cvprblue}{rgb}{0.21,0.49,0.74}
\usepackage[pagebackref,breaklinks,colorlinks,allcolors=cvprblue]{hyperref}

\title{RPGNav: Reference-Route Progress Guidance for \\ Online Topological Vision-Language Navigation}

\author{Jiankun Peng, Yuechuan Ma, Minjing Dong, Jing Han, Jufeng Yang, Ming Gao, Jianyuan Guo}
\makeatletter
\apptocmd{\@maketitle}{% Non-floating figure appended to the full-width title block in main.tex.
\noindent\begin{minipage}{\textwidth}
    \centering
    \captionsetup{hypcap=false}
    \includegraphics[width=0.97\textwidth]{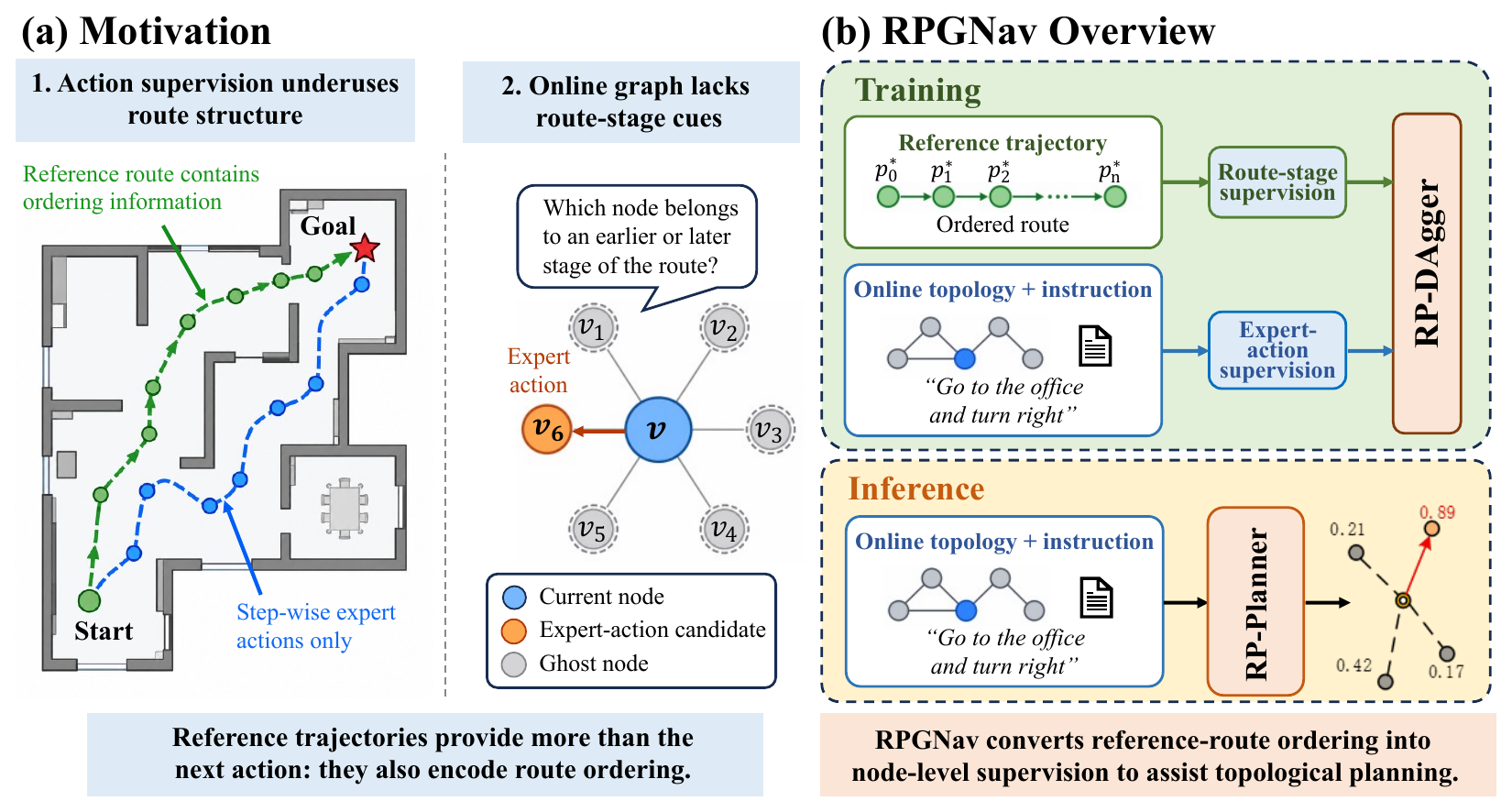}
    \captionof{figure}{\textbf{Motivation and overview of RPGNav.}
    (a) Reference trajectories encode waypoint ordering, while expert-action imitation supervises only the selected action.
    (b) RP-DAgger adds node-level route-stage supervision during training. At inference, the RP-Planner selects actions from the instruction and online topological graph without access to the reference trajectory.}
    \label{fig:overview}
\end{minipage}\par
\vspace{\baselineskip}
}{}{%
    \PackageError{RPGNav}{Unable to attach the first-page teaser}{}
}
\makeatother
\begin{document}
\maketitle
\begin{abstract}
Online topological Vision-Language Navigation (VLN) enables long-horizon planning through structured spatial memory, yet its training largely relies on step-wise expert-action supervision. While effective for learning navigation decisions, such supervision underutilizes the rich sequential structure embedded in reference trajectories, which provides valuable cues about the relative stages of different locations along a route. To better exploit this information, we propose \textbf{RPGNav}, a reference-route progress-guided framework that enriches online topological planning with node-level route-stage supervision. Specifically, \textbf{RP-DAgger} transfers reference-route ordering into auxiliary labels for nodes discovered during online exploration, complementing conventional expert-action imitation. Building upon this supervision, \textbf{RP-Planner} learns instruction-conditioned representations shared by auxiliary route-stage prediction and gated residual action scoring, enabling the planner to internalize route-ordering cues for more informed waypoint selection without requiring reference trajectories at inference. Extensive experiments on R2R-CE and RxR-CE demonstrate consistent gains in both navigation success and reference-route fidelity, showing that route-stage supervision promotes faithful route following beyond mere goal reaching. Furthermore, real-world deployment on a Unitree G1 humanoid robot validates RPGNav's effectiveness in sequential landmark navigation where the baseline fails.
\end{abstract}
    
\section{Introduction}
\label{sec:introduction}

Vision-and-Language Navigation (VLN) asks an embodied agent to follow natural-language instructions through previously unseen environments~\cite{anderson2018vision,krantz2020beyond,qi2020reverie,zhu2021soon,chen2019touchdown}. Recent vision-language models (VLMs) have substantially improved semantic grounding by leveraging large-scale multimodal pretraining~\cite{radford2021clip,hao2020prevalent,guhur2021airbert}. Video-based and streaming approaches, including NaVid, StreamVLN, and JanusVLN, illustrate how pretrained visual-language reasoning can support increasingly complex navigation behavior~\cite{navid,streamvln,janusvln}. Nevertheless, long-horizon navigation still presents challenges for persistent spatial memory and efficient processing of historical observations~\cite{chen2021hamt,kang2025adaptive}. Although memory compression and caching alleviate some of these costs~\cite{streamvln,efficientvln}, large-model inference can remain demanding for resource-constrained embodied systems.

Map-based hierarchical VLN offers a complementary approach. By decomposing navigation into waypoint prediction, online map construction, high-level planning, and low-level execution, these methods maintain an explicit spatial memory rather than repeatedly processing the entire observation history~\cite{hong2022bridging,an2023bevbert,etpnav}. Topological planners in particular organize visited locations and unexplored candidate waypoints into a compact graph, enabling instruction-conditioned decisions over a manageable high-level action space~\cite{duet,etpnav,etpr1}. This structure provides a practical foundation for efficient long-horizon navigation, but its effectiveness depends not only on the planning architecture but also on how the planner is supervised.

Online imitation learning commonly uses DAgger to query expert actions at states encountered by the student policy~\cite{ross2011reduction,etpnav,etpr1}. This mitigates the distribution shift between expert demonstrations and policy-induced trajectories: even when the agent deviates from a demonstration, the online expert can specify an action appropriate for the current graph state. However, each such target directly supervises only the current action decision. A reference trajectory also contains an ordered sequence of locations, yet this ordering is not explicitly conveyed as labels for the \emph{multiple nodes} accumulated in the evolving online topology. As illustrated in Fig.~\ref{fig:overview}(a), action imitation and reference-route ordering represent different sources of supervision.

The core challenge lies in exploiting reference-route ordering without treating the fixed demonstration as a rigid action sequence after deviations. To address this, we decouple a node's \emph{reference-route stage} from the agent's \emph{immediate action decision}. Even when the online expert directs the agent elsewhere for recovery, nodes near the reference path can receive auxiliary route-stage labels through nearest-waypoint matching. Because this stage label characterizes relative route position rather than enforcing monotonic step-by-step execution or forbidding recovery through earlier segments, reference-route stages can serve as dense node-level auxiliary targets while online expert queries continue to supervise navigation actions.

Motivated by this insight, we propose \textbf{RPGNav}, a \textbf{R}eference-route \textbf{P}rogress-\textbf{G}uided framework for online topological VLN. Within RPGNav, \textbf{RP-DAgger} converts the sequential ordering of reference waypoints into discrete route-stage labels for valid nodes discovered during student exploration. To translate this supervision into better planning decisions, \textbf{RP-Planner} learns instruction-conditioned node representations shared by an auxiliary stage-classification head and a gated residual action-scoring head: the stage objective structures the shared representation, while action imitation learns how this representation refines candidate waypoint scores. At inference time, the planner operates without any reference trajectory, as summarized in Fig.~\ref{fig:overview}(b).

Our contributions are threefold:
\begin{itemize}
    \item We propose \textbf{RP-DAgger}, a route-progress-augmented online imitation strategy that transforms reference-trajectory ordering into multi-node route-stage supervision while preserving online expert-action imitation.
    \item We design \textbf{RP-Planner}, a dual-branch topological planner that couples auxiliary route-stage classification with gated residual action scoring through shared progress-aware node representations.
    \item We evaluate RPGNav on R2R-CE and RxR-CE, with component and sensitivity analyses on R2R-CE, demonstrating consistent improvements in navigation success and route fidelity alongside real-world deployment on a Unitree G1 humanoid robot.
\end{itemize}

\section{Related Work}
\label{sec:related_work}

\subsection{VLN in Continuous Environments}

Vision-and-Language Navigation in Continuous Environments (VLN-CE) requires agents to execute low-level actions in navigable 3D spaces, removing the assumption of a predefined viewpoint graph that simplifies discrete VLN~\cite{anderson2018vision,krantz2020beyond}. Recent VLM-based agents exploit visual-language pretraining to process instructions together with current and historical observations~\cite{hong2021vlnbert,chen2021hamt}. NaVid models video-conditioned navigation, while StreamVLN, JanusVLN, AgentVLN, and Efficient-VLN investigate memory, spatial reasoning, action generation, or efficiency in this setting~\cite{navid,streamvln,janusvln,agentvln,efficientvln}. While these VLM-based systems exhibit strong semantic grounding, maintaining long-horizon spatial context across raw video streams remains memory- and compute-intensive.

An alternative line of research builds structured spatial memory and performs hierarchical planning~\cite{hong2022bridging,duet,an2023bevbert,etpnav}. ETPNav evolves a topological graph online and separates high-level waypoint selection from low-level control~\cite{etpnav}, whereas ETP-R1 strengthens this framework through large-scale pretraining and reinforcement fine-tuning~\cite{etpr1}. Other studies enhance candidate perception or map representations, including neural-radiance-based lookahead in HNR and 3D-language feature fields in g3D-LF~\cite{hnr,g3dlf}. CoMaR further studies complementary map-based and route-based policies~\cite{comar}. Rather than modifying waypoint prediction, map construction, or control, RPGNav focuses on the supervisory signal used to learn node representations for the online topological planner.

\subsection{Policy Learning and Progress Modeling}

Imitation learning remains a dominant training paradigm for VLN~\cite{fried2018speakerfollower,tan2019envdrop,wang2019rcm,li2022envedit,etpnav,etpr1}. While teacher forcing suffers from exposure bias, DAgger mitigates this issue by querying expert actions at student-visited states~\cite{ross2011reduction,etpnav,etpr1}. Nevertheless, DAgger primarily focuses on step-wise action imitation, leaving the sequential structure of reference trajectories underexploited. Recent reinforcement learning approaches further improve navigation~\cite{li2026navgrpo} through GRPO-based fine-tuning in ETP-R1 and macro-action PPO optimization~\cite{etpr1,ye2026revisiting}. Despite their effectiveness, RL-based training requires additional environment rollouts and reward-driven optimization, motivating alternative strategies that strengthen imitation supervision without reinforcement fine-tuning.

Progress estimation has also been widely explored in VLN. Self-Monitoring and the Regretful Agent estimate navigation progress, while AuxRN incorporates progress-related auxiliary reasoning~\cite{ma2019selfmonitoring,ma2019regretful,zhu2020auxrn}. More recently, Progress-Think models completed instruction prefixes, AwareVLN introduces progress-aware training, and VLN-AIEP explicitly tracks instruction-execution progress~\cite{wang2026progressthink,guo2026awarevln,huang2026vln_aiep}. These approaches primarily focus on agent-level progress or instruction completion. In contrast, RPGNav exploits the relative ordering of \emph{multiple online graph nodes} along a fixed reference trajectory, enriching topological representations through auxiliary route-stage supervision while preserving online expert-action imitation.

\section{Method}
\label{sec:method}

\subsection{Overview}

We build upon the evolving topological planning paradigm for map-based hierarchical VLN-CE~\cite{etpnav,etpr1}, in which an agent follows a natural-language instruction $W=\{w_i\}_{i=1}^{L}$ while incrementally constructing an online topological graph $G_t=(V_t,E_t)$ from egocentric panoramic RGB-D observations $O_t=\{(I^{rgb}_{t,k},I^{d}_{t,k})\}_{k=1}^{12}$ at each high-level decision step $t$. The node set $V_t$ comprises the current node, previously visited nodes, and unvisited ghost nodes localized from navigable local candidates predicted around the agent~\cite{etpnav}. At each step, a graph-language planner reasons over $G_t$ and $W$ to select a high-level target from the ghost nodes or the $\mathrm{STOP}$ token, which is then executed by a low-level controller before updating $G_{t+1}$.

Within this framework, we propose \textbf{RPGNav} to exploit the sequential structure of reference trajectories as dense node-level supervision for online topological planning. RPGNav comprises two closely coupled components: (1) \textbf{RP-DAgger}, which augments online expert-action imitation with node-level reference-route stage labels, and (2) \textbf{RP-Planner}, which introduces a progress-aware representation branch that jointly supports auxiliary route-stage classification and gated residual action scoring. Reference trajectories are used strictly during training to supervise node representations without replacing dynamic online expert actions, and no reference trajectory is required at inference time.

\subsection{Route-Progress-Augmented DAgger}
\label{sec:rp_dagger}

\begin{figure}[t]
    \centering
    \includegraphics[width=\columnwidth]{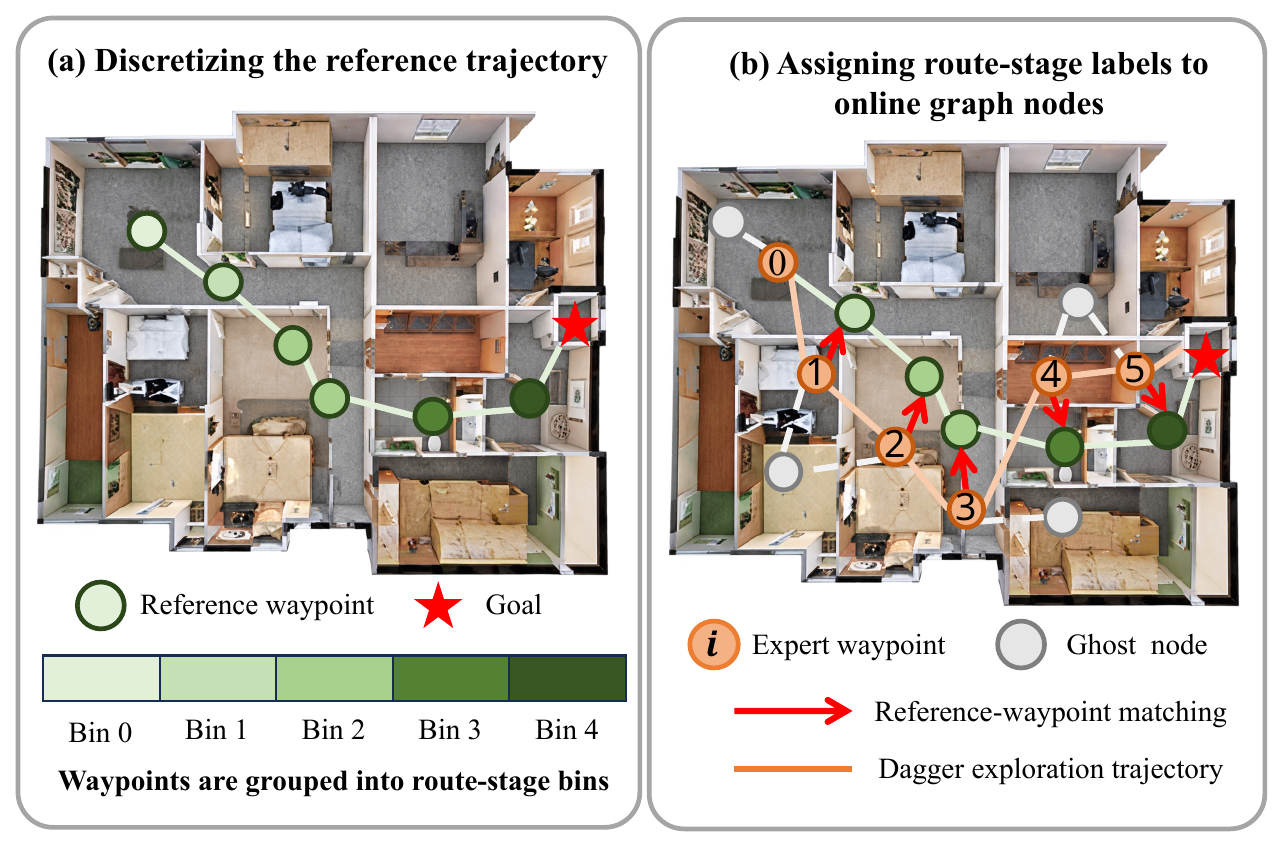}
    \caption{\textbf{Reference-route stage supervision in RP-DAgger.} (a) Reference waypoints are partitioned into stage bins using their normalized sequence indices, rather than traveled path length. (b) Student-generated online nodes are matched to their nearest reference waypoints. Nodes within $d_{\mathrm{thr}}$ receive an auxiliary stage label; nodes outside this threshold are excluded from the stage loss but remain in the navigation graph.}
    \label{fig:stage}
\end{figure}

Online imitation learning exposes the agent to states induced by its own policy and queries an expert action under the current graph state~\cite{ross2011reduction,etpnav}.
This provides effective supervision for the current decision, but each step ultimately supplies only an action target.
In contrast, the reference trajectory contains an ordered sequence of locations that can provide additional supervision for multiple nodes in the evolving topology.
We therefore propose \textbf{RP-DAgger}, which retains online expert-action supervision while augmenting it with node-level reference-route stage labels.
Figure~\ref{fig:stage} illustrates the assignment procedure: fixed reference waypoints define ordered stage bins, and the nodes in the student's online topology inherit a bin only when a sufficiently close reference waypoint is available.

For each episode, let the fixed reference trajectory be
\begin{equation}
\tau^{*}
=
\{p_m^{*}\}_{m=0}^{M-1},
\end{equation}
where $p_m^{*}$ denotes the 3D position of the $m$-th reference waypoint.
We describe the relative stage of each reference waypoint using its normalized sequence index:
\begin{equation}
\rho_m
=
\frac{m}{\max(M-1,1)},
\qquad
\rho_m\in[0,1].
\end{equation}
Here, $\rho_m$ represents the relative ordering of the waypoint along the reference trajectory rather than the fraction of physical path length already traveled.

For an online graph node $v_i$ at position $p_i$, we find its nearest reference waypoint:
\begin{equation}
m_i
=
\mathop{\arg\min}_{m}
\left\|
p_i-p_m^{*}
\right\|_2.
\end{equation}
This nearest-waypoint matching provides auxiliary route-stage labels without replacing the dataset-specific online expert-action targets. The fixed reference trajectory is not assumed to define an optimal recovery route from arbitrary student states.
To restrict auxiliary supervision to the vicinity of the reference route, we supervise a node only when
\begin{equation}
\min_m
\left\|
p_i-p_m^{*}
\right\|_2
\leq d_{\mathrm{thr}},
\end{equation}
where $d_{\mathrm{thr}}$ is a distance threshold.

For each valid node, its relative route stage is discretized into $B$ bins:
\begin{equation}
y_i
=
\min
\left(
\left\lfloor
B\rho_{m_i}
\right\rfloor,
B-1
\right).
\end{equation}
Given the stage prediction $q_i$ from the RP-Planner's Progress Head (Sec.~\ref{sec:rp_planner}), the auxiliary route-stage loss at step $t$ is
\begin{equation}
\mathcal{L}_{\mathrm{prog}}^{t}
=
\sum_{i\in\mathcal{V}_{t}^{\mathrm{valid}}}
\mathrm{CE}(q_i,y_i),
\end{equation}

where $\mathcal{V}_{t}^{\mathrm{valid}} = \{v_i \in V_t \mid \min_m \|p_i - p_m^*\|_2 \leq d_{\mathrm{thr}}\}$ denotes the set of online nodes with reliable reference-route assignments. Out-of-threshold nodes and the $\mathrm{STOP}$ token are excluded from $\mathcal{L}_{\mathrm{prog}}^{t}$ but remain in $G_t$ for candidate action scoring. Whereas conventional DAgger supervises only a single target action per decision step, $\mathcal{L}_{\mathrm{prog}}^{t}$ provides dense, multi-node supervision that anchors the accumulated spatial memory to the sequential progression of the reference route. Alongside stage supervision, RP-DAgger retains the standard online action imitation objective. Given the expert action $a_t^{*}$ queried at the current online graph state $G_t$, the action imitation loss is
\begin{equation}
    \mathcal{L}_{\mathrm{IL}}^t = -\log P(a_t=a_t^* \mid G_t,W).
\end{equation}
Following standard protocol~\cite{etpnav,etpr1}, the online expert $a_t^*$ on R2R-CE selects the ghost node with the shortest geodesic distance to the final goal (or $\mathrm{STOP}$ within the goal radius), whereas on RxR-CE it selects the ghost node closest to the next unvisited reference subgoal to preserve path fidelity. Thus, $a_t^{*}$ dynamically guides step-wise navigation and recovery from student-visited states, while $y_i$ provides consistent global stage context across $G_t$.

The two objectives are jointly optimized during online training:
\begin{equation}
\mathcal{L}
=
\frac{w_{\mathrm{ML}}}{N_{\mathrm{act}}}
\sum_{e,t}
\left(
\mathcal{L}_{\mathrm{IL}}^{e,t}
+
\lambda_{\mathrm{prog}}
\mathcal{L}_{\mathrm{prog}}^{e,t}
\right),
\end{equation}
where $\lambda_{\mathrm{prog}}$ controls the contribution of reference-route stage supervision,
$w_{\mathrm{ML}}$ denotes the imitation-learning weight, and $N_{\mathrm{act}}$ is the number of valid action-supervised steps used for normalization.

Through this joint objective, the reference trajectory provides structured node-level supervision during training without replacing the dynamically queried expert action.
At inference time, RPGNav requires only the instruction, online observations, and the constructed topology.

\subsection{Route-Progress Planner}
\label{sec:rp_planner}

\begin{figure*}[t]
    \centering
    \includegraphics[width=0.95\textwidth]{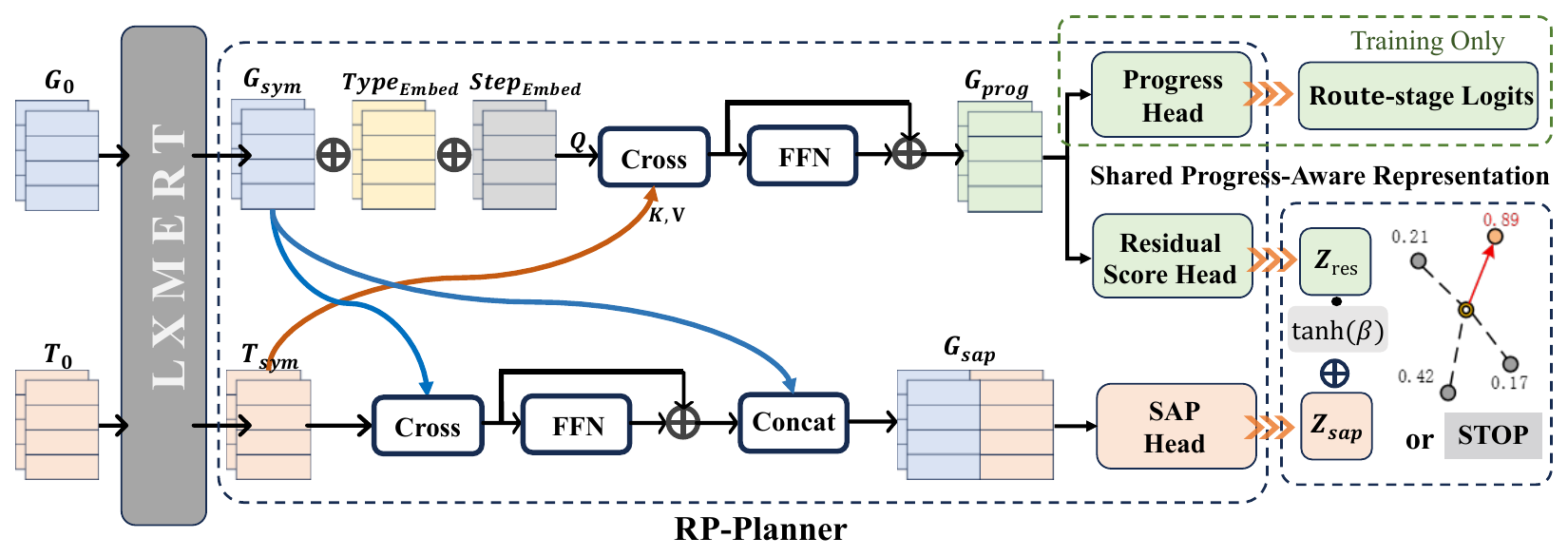}
    \caption{\textbf{Architecture of the RP-Planner.} The original SAP branch produces base action scores. In parallel, a progress branch produces shared node representations for route-stage classification (training only) and residual action scoring. The residual is gated and added to the base score before action selection. The predicted route-stage logits do not directly determine the selected action.}
    \label{fig:planner}
\end{figure*}

To learn from the joint supervision introduced above, we preserve the original graph-language planning branch for standard candidate scoring and introduce an additional route-progress branch to exploit reference-route ordering information.
Figure~\ref{fig:planner} illustrates the resulting two-branch architecture: the standard SAP branch produces base navigation scores, while a shared progress-aware representation supports both auxiliary classification and a learned residual action score.

Given the initial graph tokens $G_0$ and instruction tokens $T_0$, the cross-modal encoder~\cite{tan2019lxmert} produces
\begin{equation}
G_{\mathrm{sym}}, T_{\mathrm{sym}}
=
\mathrm{LXMERT}(G_0,T_0),
\end{equation}
where
$G_{\mathrm{sym}}\in\mathbb{R}^{N_g\times d}$
and
$T_{\mathrm{sym}}\in\mathbb{R}^{N_t\times d}$
denote the contextualized graph-node and instruction-token representations, respectively.
The original SAP branch produces $G_{\mathrm{sap}}$ for standard SAP scoring.

In parallel, the RP-Planner constructs a progress-aware representation from the contextualized graph features. We incorporate node-type and step embeddings to provide structural and temporal context for the evolving online topology:
\begin{equation}
\bar{G}
=
\mathrm{LN}
\left(
G_{\mathrm{sym}}+E_{\mathrm{type}}+E_{\mathrm{step}}
\right),
\end{equation}

where $E_{\mathrm{type}}$ distinguishes STOP, current, visited, and ghost nodes, while $E_{\mathrm{step}}$ encodes the high-level decision step at which each node is first generated in the online topological graph. These embeddings characterize the online graph state, whereas reference-route stage information is learned through the auxiliary supervision introduced in Sec.~\ref{sec:rp_dagger}.
The resulting graph representation queries the instruction tokens through cross-attention:
\begin{equation}
G_{\mathrm{att}}
=
\mathrm{CrossAttn}
\left(
Q=\bar{G},
K=T_{\mathrm{sym}},
V=T_{\mathrm{sym}}
\right),
\end{equation}
followed by a residual feed-forward transformation:
\begin{equation}
G_{\mathrm{prog}}
=
G_{\mathrm{att}}
+
\mathrm{FFN}(G_{\mathrm{att}}).
\end{equation}

The resulting $G_{\mathrm{prog}}$ is shared by two task-specific heads.
The \emph{Progress Head} predicts the reference-route stage of valid graph nodes,
\begin{equation}
q_i
=
f_{\mathrm{prog}}
\left(
g_i^{\mathrm{prog}}
\right),
\qquad
q_i\in\mathbb{R}^{B},
\end{equation}
where $B$ is the number of route-stage bins.
Meanwhile, the \emph{Residual Score Head} predicts an action-score residual,
\begin{equation}
z_i^{\mathrm{res}}
=
f_{\mathrm{res}}
\left(
g_i^{\mathrm{prog}}
\right).
\end{equation}

The original SAP head provides the base navigation score
\begin{equation}
z_i^{\mathrm{sap}}
=
f_{\mathrm{sap}}
\left(
g_i^{\mathrm{sap}}
\right).
\end{equation}
We combine the two scores using a learnable gated residual:
\begin{equation}
z_i
=
z_i^{\mathrm{sap}}
+
\tanh(\beta)z_i^{\mathrm{res}},
\end{equation}
where $\beta$ is a learnable scalar that may increase or decrease the residual contribution. The fusion is applied to available ghost actions and STOP; stage-classification labels are not assigned to STOP.
The route-stage loss backpropagates through the progress branch into the shared cross-modal encoder, refining graph representations used by the original SAP branch.
Meanwhile, the Residual Score Head learns an additional action-score correction through imitation learning.
Thus, route-stage supervision benefits navigation through shared representation learning rather than directly converting predicted progress labels into action preferences.

After masking unavailable graph nodes, the action distribution over
$\mathcal{A}_t=V_t^{\mathrm{ghost}}\cup\{\mathrm{STOP}\}$
is
\begin{equation}
P(a_t=i\mid G_t,W)
=
\frac{\exp(z_i)}
{\sum_{j\in\mathcal{A}_t}\exp(z_j)}.
\end{equation}
The selected high-level action is subsequently executed by the low-level controller.

\section{Experiments}
\label{sec:experiments}

\begin{table*}[t]
\centering
\caption{\textbf{Comparison on R2R-CE and RxR-CE Val-Unseen.} IL/RL denote imitation/reinforcement learning; Micro/Macro denote low-level actions/high-level waypoints. S.RGB/M.RGB denote single-view/multi-view panoramic RGB observations; Depth and Odo.\ denote depth and odometry inputs. NE is in meters; other metrics are percentages. Bold indicates the best result in each metric column.}
\label{tab:main_results}
\small
\setlength{\tabcolsep}{3.1pt}
\renewcommand{\arraystretch}{1.0}
\begin{adjustbox}{max width=\textwidth}
\begin{tabular}{@{}*{17}{c}@{}}
\toprule
\multirow{2}{*}{Method}
& \multirow{2}{*}{Params}
& \multirow{2}{*}{Training}
& \multirow{2}{*}{Action}
& \multicolumn{4}{c}{Observation}
& \multicolumn{5}{c}{R2R-CE Val-Unseen}
& \multicolumn{4}{c}{RxR-CE Val-Unseen} \\
\cmidrule(lr){5-8}
\cmidrule(lr){9-13}
\cmidrule(l){14-17}
& & & &
S.RGB & M.RGB & Depth & Odo. &
NE$\downarrow$ & OSR$\uparrow$ & SR$\uparrow$ & SPL$\uparrow$ & nDTW$\uparrow$ &
NE$\downarrow$ & SR$\uparrow$ & SPL$\uparrow$ & nDTW$\uparrow$ \\
\midrule

Uni-NaVid~\cite{uninavid}
& 7B & IL & Micro
& $\checkmark$ & & &
& 5.58 & 53.3 & 47.0 & 42.7 & --
& 6.24 & 48.7 & 40.9 & -- \\

VLN-R1~\cite{vlnr1}
& 7B & IL+RL & Micro
& $\checkmark$ & & &
& 7.00 & 41.2 & 30.2 & 21.8 & --
& 10.4 & 22.3 & 17.5 & -- \\

StreamVLN~\cite{streamvln}
& 7B & IL & Micro
& $\checkmark$ & & &
& 4.73 & 65.5 & 57.4 & 51.1 & --
& 5.72 & 53.9 & 45.1 & 63.7 \\

JanusVLN~\cite{janusvln}
& 7B & IL & Micro
& $\checkmark$ & & &
& 4.78 & 65.2 & 60.5 & \textbf{56.8} & --
& 6.06 & 56.2 & 47.5 & 62.1 \\

\midrule

ETPNav~\cite{etpnav}
& 0.3B & IL & Macro
& & $\checkmark$ & $\checkmark$ & $\checkmark$
& 4.74 & 64.38 & 57.16 & 49.34 & 62.26
& 5.97 & 53.40 & 43.58 & 60.74 \\

BEVBert~\cite{an2023bevbert}
& 0.3B & IL & Macro
& & $\checkmark$ & $\checkmark$ & $\checkmark$
& 4.62 & 67.16 & 59.22 & 49.21 & 60.36
& -- & -- & -- & -- \\

g3D-LF~\cite{g3dlf}
& 0.3B & IL & Macro
& & $\checkmark$ & $\checkmark$ & $\checkmark$
& 4.48 & 67.81 & 60.03 & 50.60 & 62.76
& -- & -- & -- & -- \\

CoMaR~\cite{comar}
& 0.7B & IL & Macro
& & $\checkmark$ & $\checkmark$ & $\checkmark$
& 4.15 & 69.82 & 63.84 & 54.58 & 64.64
& 5.22 & 57.39 & 47.04 & 63.96 \\

ETP-R1 (DAgger)~\cite{etpr1}
& 0.5B & IL & Macro
& & $\checkmark$ & $\checkmark$ & $\checkmark$
& 4.11 & 68.62 & 63.24 & 54.30 & 64.53
& 5.42 & 58.26 & 48.19 & 63.78 \\

ETP-R1 (GRPO)~\cite{etpr1}
& 0.5B & IL+RL & Macro
& & $\checkmark$ & $\checkmark$ & $\checkmark$
& 3.94 & 71.45 & 65.24 & 55.77 & 66.01
& 5.25 & 59.39 & 48.60 & 65.06 \\

\midrule
\rowcolor{gray!25}
\textbf{RPGNav (RP-DAgger)}
& 0.5B & IL & Macro
& & $\checkmark$ & $\checkmark$ & $\checkmark$
& 3.92 & 71.56 & 65.52 & 56.01 & 66.08
& 5.17 & 60.01 & 49.06 & 65.29 \\

\rowcolor{gray!25}
\textbf{RPGNav (GRPO)}
& 0.5B & IL+RL & Macro
& & $\checkmark$ & $\checkmark$ & $\checkmark$
& \textbf{3.90} & \textbf{72.97} & \textbf{66.65} & 56.59 & \textbf{67.55}
& \textbf{5.08} & \textbf{60.54} & \textbf{50.21} & \textbf{66.02} \\

\bottomrule
\end{tabular}
\end{adjustbox}
\end{table*}

\subsection{Experimental Setup}

\paragraph{Datasets.}
We conduct experiments on the Matterport3D (MP3D) indoor scenes under the standard VLN-CE setting~\cite{chang2017matterport3d}.
MP3D provides photorealistic 3D environments with panoramic RGB-D observations, enabling agents to navigate in continuous spaces with low-level actions~\cite{savva2019habitat}.
Following previous VLN-CE works, we evaluate RPGNav on two standard benchmarks, R2R-CE and RxR-CE~\cite{krantz2020beyond,ku2020rxr}.
R2R-CE transfers the Room-to-Room navigation task into continuous environments, where each episode contains an English instruction paired with a reference trajectory.
RxR-CE contains longer and more detailed multilingual instructions and places greater emphasis on long-horizon route following~\cite{ku2020rxr}.
We report results on the Val-Unseen splits of both datasets to evaluate generalization to unseen environments.

\paragraph{Evaluation Metrics.}
We report Navigation Error (NE), Oracle Success Rate (OSR), Success Rate (SR), and Success weighted by Path Length (SPL) to evaluate navigation accuracy and efficiency. We additionally report normalized Dynamic Time Warping (nDTW) on both benchmarks, including R2R-CE, to assess trajectory fidelity to the reference route beyond goal-reaching success.

\paragraph{Implementation Details.}
Our experiments are conducted on two NVIDIA RTX 4090 GPUs. The model is initialized from the pretrained ETP-R1 checkpoint~\cite{etpr1}. We first perform 20,000 iterations of standard DAgger fine-tuning, during which the visual encoders, language encoder, and waypoint prediction module are frozen. We then conduct RP-DAgger training for another 10,000 iterations, optimizing the planner and task-specific heads. For RPGNav (RP-DAgger), we directly use the final checkpoint after 10,000 RP-DAgger iterations for evaluation.
For the reported experiments, the reference-route assignment threshold is $d_{\mathrm{thr}}=3.0$ m, the route-stage bin count is $B=10$, and $\lambda_{\mathrm{prog}}=0.1$.

\subsection{Comparison with Representative Methods}

\paragraph{Results on R2R-CE.}
As shown in Table~\ref{tab:main_results}, RPGNav (RP-DAgger) outperforms the compared IL-trained topological planners on R2R-CE Val-Unseen. It achieves 65.52\% SR and 56.01\% SPL, improving over ETP-R1 (DAgger) by 2.28 and 1.71 percentage points, respectively. Without reinforcement learning, it also achieves lower NE and higher OSR and SR than ETP-R1 (GRPO), with comparable SPL and nDTW. Compared with VLM-based methods, RPGNav uses only 0.5B parameters yet exceeds the 7B StreamVLN and JanusVLN models in SR by 8.12 and 5.02 percentage points, respectively. These results demonstrate the effectiveness of reference-route progress guidance for topological planning.

Beyond goal-reaching metrics, we report nDTW on R2R-CE to directly evaluate reference-route adherence, as reaching the destination alone does not guarantee that the agent followed the instructed path~\cite{jain2019r4r}. For the compared topological baselines, we additionally evaluate R2R-CE nDTW using their publicly available checkpoints under the same evaluation protocol. RP-DAgger improves nDTW by +1.55 over ETP-R1 (DAgger) (66.08 vs. 64.53), confirming that node-level route-stage supervision guides the agent along trajectories that are substantially more faithful to the reference route. We additionally apply GRPO post-training following the configuration of ETP-R1, further improving R2R-CE nDTW from 66.08 to 67.55.

\paragraph{Results on RxR-CE.}
We further evaluate RPGNav on the more challenging RxR-CE Val-Unseen split. As shown in Table~\ref{tab:main_results}, RPGNav trained with RP-DAgger consistently improves all reported metrics over the compared topological baselines. In particular, it increases nDTW from 63.78 to 65.29 over ETP-R1 (DAgger), indicating better trajectory fidelity in addition to improved navigation success. Since RxR-CE contains longer and more detailed instructions and places stronger emphasis on following the demonstrated route, these results further support the usefulness of reference-route ordering information for topological navigation.

\subsection{Ablation Study}

\paragraph{Main Components.}
Table~\ref{tab:main_ablation} analyzes the main components of RPGNav.
The Base Planner corresponds to the original SAP planner trained with standard DAgger.
The \emph{w/o RP-DAgger} variant introduces the additional planner branch but removes reference-route stage supervision, while \emph{Extra DAgger} continues standard DAgger training for the same additional training budget.

The Extra DAgger control does not improve SR or SPL relative to the base planner, indicating that additional optimization iterations alone do not explain the gains in this experiment.
In contrast, removing only the residual action score while retaining route-stage supervision already improves SR from 63.24 to 64.36 and SPL from 54.30 to 54.87. Even without residual scoring, the route-stage loss continues to optimize the shared cross-modal encoder, thereby enhancing the representations used by the original SAP branch. Reintroducing residual scoring further improves SR to 65.52 and SPL to 56.01. These results support the effectiveness of both node-level route-stage supervision and learned residual scoring in improving navigation performance.

\begin{table}[!t]
\centering
\caption{Ablation study of the main components on R2R-CE Val-Unseen.}
\small
\renewcommand{\arraystretch}{1.12}
\setlength{\tabcolsep}{3.0pt}
\begin{tabular}{@{}lccccc@{}}
\hline
Method & NE$\downarrow$ & OSR$\uparrow$ & SR$\uparrow$ & SPL$\uparrow$ & nDTW$\uparrow$ \\
\hline
Base Planner & 4.11 & 68.62 & 63.24 & 54.30 & 64.53 \\
w/o RP-DAgger & 4.09 & 68.73 & 63.34 & 54.20 & 64.87 \\
Extra DAgger & 4.08 & 69.06 & 62.81 & 53.48 & 64.18 \\
w/o Residual Score & 3.93 & 70.50 & 64.36 & 54.87 & 65.22 \\
\rowcolor{gray!25}
\textbf{RPGNav Full} & \textbf{3.92} & \textbf{71.56} & \textbf{65.52} & \textbf{56.01} & \textbf{66.08} \\
\hline
\end{tabular}
\label{tab:main_ablation}
\end{table}

\begin{table}[!t]
\centering
\caption{Ablation study of node-state embeddings in the RP-Planner on R2R-CE Val-Unseen.}
\small
\renewcommand{\arraystretch}{1.12}
\setlength{\tabcolsep}{1.6pt}
\begin{tabular}{@{}lcccccc@{}}
\hline
Method & NE$\downarrow$ & OSR$\uparrow$ & SR$\uparrow$ & SPL$\uparrow$ & Total (s) & Avg./Ep. (s) \\
\hline
w/o Type Emb.
& 3.94 & 70.92 & 65.33 & 55.87 & 778.78 & 0.42 \\

w/o Step Emb.
& 3.97 & 70.03 & 65.21 & 55.44 & 776.85 & 0.42 \\

w/o Type \& Step
& 4.00 & 69.98 & 64.10 & 54.66 & 744.47 & 0.40 \\

\rowcolor{gray!25}
\textbf{RP-Planner Full}
& \textbf{3.92} & \textbf{71.56} & \textbf{65.52} & \textbf{56.01} & 779.15 & 0.42 \\
\hline
\end{tabular}
\label{tab:rp_planner_ablation}
\end{table}

\paragraph{Node-State Embeddings.}
Table~\ref{tab:rp_planner_ablation} ablates the structural node-type embedding ($E_{\mathrm{type}}$) and temporal creation-step embedding ($E_{\mathrm{step}}$) in the RP-Planner. Removing either embedding degrades navigation accuracy, and removing both leads to the largest performance drop, with SR and SPL decreasing by 1.42 and 1.35 percentage points, respectively. These results support the complementary roles of node-type and creation-step embeddings in learning route-stage-aware node representations. Moreover, incorporating both embeddings incurs negligible computational overhead, adding only 0.02 s per episode (0.42 s vs. 0.40 s, or 4.7\% in total evaluation time) while boosting SR from 64.10\% to 65.52\% and SPL from 54.66\% to 56.01\%. 

\paragraph{Sensitivity to Route-Stage Granularity.}
Table~\ref{tab:bin_sensitivity} evaluates different numbers of route-stage bins.
The effect of $B$ is non-monotonic.
A coarse discretization with $B=5$ achieves the highest SPL, but yields weaker NE, OSR, and SR.
Increasing the number of bins to $B=10$ provides finer supervision over the ordering of reference waypoints and achieves the best overall success-related performance.
Further increasing the granularity to $B=15$ reduces performance, suggesting that overly fine discretization makes stage classification more difficult and reduces the number of training examples available for each category.
We therefore use $B=10$ as the default setting.

\paragraph{Sensitivity to Reference-Route Assignment Threshold.}
Table~5 examines the distance threshold $d_{\mathrm{thr}}$ governing valid route-stage assignments. All tested thresholds outperform the variant without RP-DAgger, showing consistent benefits across the tested settings. Since the stage loss is summed over valid nodes, the threshold affects not only supervision coverage and label reliability but also the effective strength of auxiliary supervision.

At $d_{\mathrm{thr}}=1.0$ m, only nodes close to the reference route receive stage labels. This selective supervision yields the highest SPL, but lower SR and OSR than the default setting. Increasing the threshold to $5.0$ m broadens supervision coverage but may introduce less reliable stage assignments for nodes farther from the reference route, potentially contributing to the observed performance decline. In contrast, $d_{\mathrm{thr}}=3.0$ m achieves the best NE, OSR, SR, and nDTW while maintaining competitive SPL. These results favor an intermediate threshold that balances supervision coverage, assignment reliability, and auxiliary supervision strength. We therefore adopt $3.0$ m as the default.

\begin{table}[!t]
\centering
\caption{Sensitivity analysis of the route-stage bin number $B$ on R2R-CE Val-Unseen.}
\small
\renewcommand{\arraystretch}{1.12}
\setlength{\tabcolsep}{6.0pt}
\begin{tabular}{@{}cccccc@{}}
\hline
$B$ & NE$\downarrow$ & OSR$\uparrow$ & SR$\uparrow$ & SPL$\uparrow$ & nDTW$\uparrow$ \\
\hline
3 & 3.98 & 69.92 & 64.27 & 55.93 & 64.62 \\
5 & 4.02 & 69.28 & 64.44 & \textbf{56.40} & 65.76 \\
\rowcolor{gray!25}
10 & \textbf{3.92} & \textbf{71.56} & \textbf{65.52} & 56.01 & \textbf{66.08} \\
15 & 4.01 & 69.43 & 64.00 & 55.91 & 64.77 \\
\hline
\end{tabular}
\label{tab:bin_sensitivity}
\end{table}

\begin{table}[!t]
\centering
\caption{Sensitivity analysis of the reference-route supervision threshold $d_{\mathrm{thr}}$ on R2R-CE Val-Unseen. The number of route-stage bins is fixed to $B=10$.}
\small
\renewcommand{\arraystretch}{1.12}
\setlength{\tabcolsep}{6.0pt}
\begin{tabular}{@{}lccccc@{}}
\hline
$d_{\mathrm{thr}}$ & NE$\downarrow$ & OSR$\uparrow$ & SR$\uparrow$ & SPL$\uparrow$ & nDTW$\uparrow$ \\
\hline
w/o RP-DAgger & 4.09 & 68.73 & 63.34 & 54.20 & 64.87 \\
1.0 m & 4.04 & 69.22 & 64.00 & \textbf{56.24} & 65.74 \\
\rowcolor{gray!25}
3.0 m & \textbf{3.92} & \textbf{71.56} & \textbf{65.52} & 56.01 & \textbf{66.08} \\
5.0 m & 4.04 & 69.22 & 63.95 & 54.95 & 65.13 \\
\hline
\end{tabular}
\label{tab:threshold_sensitivity}
\end{table}

\begin{figure}[t]
    \centering
    \includegraphics[width=\columnwidth]{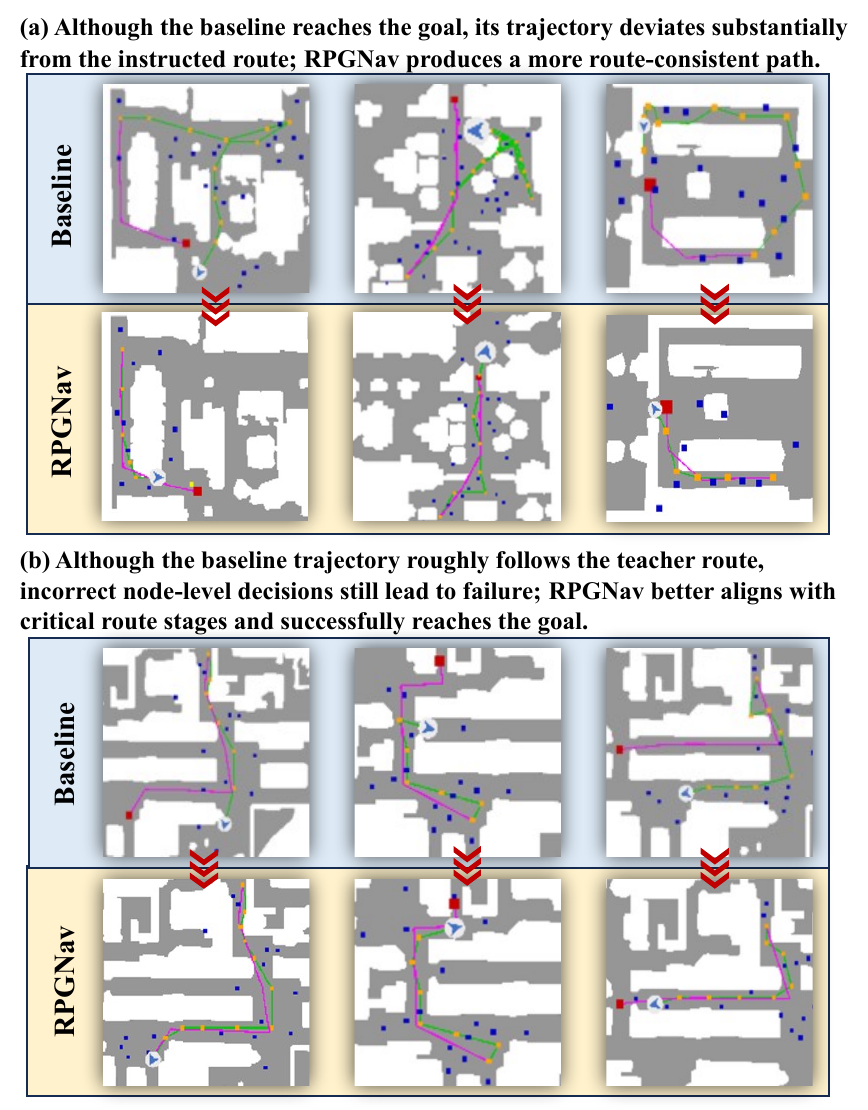}
    \caption{\textbf{Qualitative navigation comparisons on unseen scenes under the same instruction.} (a) Improved route adherence. (b) Successful navigation where the baseline fails. Purple and green lines denote reference and executed paths, respectively.}
    \label{fig:qualitative}
\end{figure}

\paragraph{Qualitative Analysis.}
Figure~\ref{fig:qualitative} visualizes representative trajectory comparisons on unseen environments. In the upper group (a), although both agents eventually reach the goal, the baseline takes detours that deviate substantially from the instructed path, whereas RPGNav closely tracks the reference trajectory. In the lower group (b), the baseline selects erroneous intermediate waypoints at ambiguous intersections and fails to recover, whereas RPGNav remains aligned with critical route stages and reaches the destination. Together with our quantitative nDTW gains, these visualizations confirm that route-stage supervision effectively curbs off-route drifting during long-horizon navigation.

\subsection{Real-World Evaluation}
\label{sec:real_world}

\begin{figure}[!t]
    \centering
    \includegraphics[width=\columnwidth]{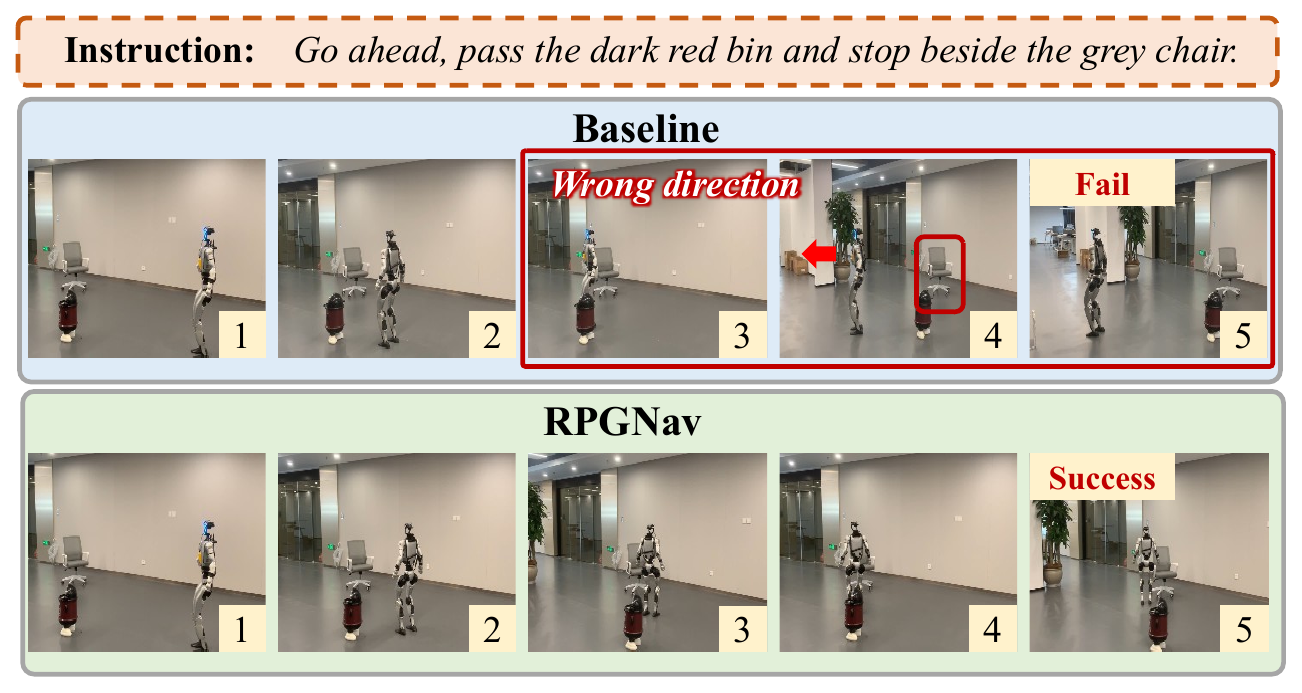}
    \caption{\textbf{Real-world navigation on a G1 robot under the same instruction.} The baseline (top) turns incorrectly after the first landmark and fails, while RPGNav (bottom) reaches the goal. Numbers indicate execution order.}
    \label{fig:real_world}
\end{figure}

\paragraph{Setup.}
We evaluate physical-world deployment on a Unitree G1 robot using a sequential landmark-following task (Fig.~\ref{fig:real_world}).
Given the hardware constraints, two Intel RealSense D435i RGB-D cameras are mounted vertically on the chest and abdomen, and their images are stitched to provide a $90^{\circ}$ vertical field of view.
At each planning round, the robot rotates in place through a full turn to capture RGB-D observations at 12 headings spaced $30^{\circ}$ apart, which are stitched into a panorama.
Image stitching and policy inference run on an external computer equipped with an NVIDIA RTX 4090 GPU, while the robot's onboard motion controller executes the selected waypoints.
The instruction requires the robot to first pass a dark red bin and then stop beside a grey chair.
We compare the base ETP-R1 planner, without either RP-DAgger or the RP-Planner, against full RPGNav.

\paragraph{Results and Analysis.}
Both methods reach the first landmark, but their behavior diverges when moving on to the second target.
After passing the bin, the baseline selects a direction away from the chair and fails to complete the instruction, whereas RPGNav continues in the correct direction and successfully completes the task.
The second-round deployment logs agree with this contrast: the baseline selects a rear-left waypoint in its local observation frame, while RPGNav selects a front-left waypoint.
The contrast highlights the transition between successive instruction landmarks: reaching an intermediate object alone is insufficient if the subsequent directional decision is inconsistent with the remaining instruction.
RPGNav's successful continuation is consistent with the motivation for learning route-stage-aware representations that support instruction-conditioned action selection.

\section{Conclusion}
\label{sec:conclusion}

We presented \textbf{RPGNav}, which augments online topological VLN with node-level supervision from reference-route ordering. RP-DAgger retains online expert actions for decision supervision while assigning route-stage targets to valid online nodes. The RP-Planner links auxiliary stage classification with gated residual action scoring and requires no reference trajectory at inference. Results on R2R-CE and RxR-CE show improved navigation, with ablations highlighting the contribution of stage supervision. A real-robot case study further demonstrates successful landmark following where the baseline turns incorrectly.

\section*{LLM Usage Statement}

OpenAI Codex was used to assist with research code implementation, manuscript drafting and editing, organization of related work and references, and LaTeX typesetting. Its writing assistance included presenting the method and discussing experimental results based on author-provided materials. Schematic illustrations were drawn manually by the authors. Google Gemini was additionally used to revise manuscript wording and improve clarity. The authors take full responsibility for the code, experimental results, figures, citations, and final manuscript. 

{
    \small
    \bibliographystyle{ieeenat_fullname}
    \bibliography{main}
}


\end{document}

\setcounter{page}{1}
\maketitlesupplementary
\raggedbottom
\setcounter{section}{0}
\renewcommand{\thesection}{\Alph{section}}
\renewcommand{\thetable}{S\arabic{table}}
\renewcommand{\thefigure}{S\arabic{figure}}
\renewcommand{\theequation}{S\arabic{equation}}
\input{sec/X_suppl}
{\small
\bibliographystyle{ieeenat_fullname}
\bibliography{main}
}